\documentclass[10pt,twocolumn,letterpaper]{article}

\usepackage{cvpr}              

\usepackage{pifont}
\usepackage{xcolor}
\usepackage{booktabs}
\usepackage{array}
\usepackage{tabularx}
\usepackage{multirow}
\usepackage{amsmath}
\usepackage{amssymb}
\usepackage{colortbl}
\usepackage[accsupp]{axessibility}

\usepackage[T1]{fontenc}
\usepackage{multirow}

\usepackage{placeins}
\usepackage{microtype}

\usepackage{algorithm}
\usepackage[
  indLines=true,
  noEnd=false,
  italicComments=false,
  commentColor=black
]{algpseudocodex}

\tikzset{algpxIndentLine/.style={draw=black,thin}}

\definecolor{cvprblue}{rgb}{0.21,0.49,0.74}
\usepackage[pagebackref,breaklinks,colorlinks,allcolors=cvprblue]{hyperref}

\def\confName{CVPR}
\def\confYear{2027}

\title{Stronger Together, Robust Apart? Rethinking Modality Robustness in \\ Multimodal Object Detection}

\author{
Maoxun Yuan$^{1}$\thanks{Equal contribution.} \
Qihao Xu$^{1}$\footnotemark[1] \
Tianyi Zhao$^{1}$ 
Xingxing Wei$^{1}$ \\
$^{1}$Beihang University\\
{\tt\small 
\{yuanmaoxun,xuqihao,ty\_zhao,xxwei\}@buaa.edu.cn
}
}

\begin{document}
\maketitle
\begin{abstract}
RGB-infrared object detection exploits complementary visual and thermal information, yet multimodal joint training may compromise the robustness of individual modalities. In this paper, we observe that RGB and infrared representations learned jointly exhibit greater performance degradation under noise environments than their unimodal counterparts. Although Sharpness-Aware Minimization (SAM) offers a promising route to improved modality robustness, its global and fixed perturbation allocation overlooks modality-specific optimization sensitivity. Therefore, we propose Modality-Sensitive Sharpness-Aware Minimization (\textbf{MS-SAM}), a plug-in optimization strategy for robust RGB-infrared detection. Specifically, Modality-specific Sensitivity Estimation (MSE) uses symmetric parameter probes to quantify the local directional curvature of each modality branch. Sensitivity-guided Perturbation Allocation (SPA) then selectively perturbs the more sensitive modality and adapts the perturbation radius using historical sensitivity estimates, while retaining joint optimization of the entire detector. Experiments on FLIR, LLVIP, and KAIST datasets show consistent gains across diverse fusion architectures, improving detection accuracy and robustness without modifying network architectures.
\end{abstract}

\section{Introduction}

Multimodal object detection (MMOD) has attracted increasing attention due to its ability to exploit complementary information from heterogeneous sensors, particularly visible (RGB) and infrared (IR) cameras. Compared with unimodal detectors, RGB-IR detectors offer greater adaptability to challenging environments by integrating rich visual textures of RGB images with thermal information provided by infrared images. Existing studies \cite{yuan2025unirgb,zhang2024e2e,yuan2022translation,yuan2024c2former} have made substantial progress in multimodal detection through cross-modal alignment  \cite{yuan2022translation,yuan2024improving,fu2024cf}, complementary feature fusion \cite{zhao2025removal,yuan2024c2former}, and modality-aware representation learning \cite{li2022confidence,feng2026infranet}. Despite these advances, these methods generally assume that both modalities provide sufficiently reliable information, while overlooking their varying susceptibility to environmental disturbances in real-world scenarios. Such modality-specific degradations introduce substantial uncertainty into multimodal visual perception \cite{gao2026ra}, making robust object detection particularly challenging.

\begin{figure*}[t]
    \centering
    \makebox[\columnwidth][c]{\includegraphics[width=1\linewidth]{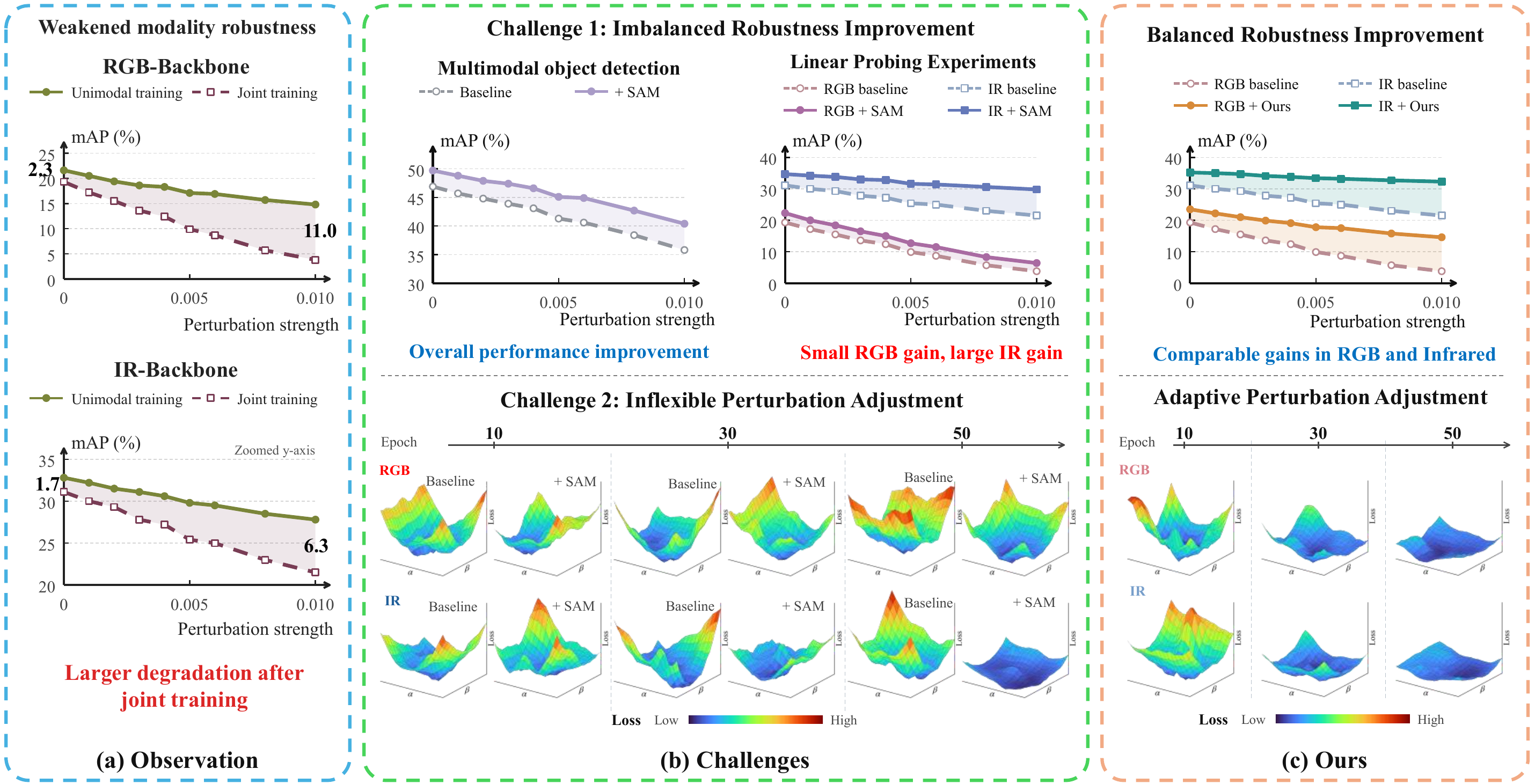}}
    \caption{\textbf{Motivation of the proposed MS-SAM.} We evaluate modality-specific robustness through linear probing by training detection heads on frozen RGB and IR backbones from unimodal and joint training under increasing noise perturbations. (a) Multimodal joint training leads to greater robustness degradation in both RGB and IR representations compared with independent unimodal training. (b) Conventional SAM improves overall detection performance but suffers from imbalanced modality-specific robustness gains and inflexible perturbation adjustment. (c) Our MS-SAM achieves more balanced robustness improvements through adaptive perturbation allocation, leading to progressively flatter loss landscapes for both modalities. }
    \label{fig:intro_motivation}
    \vspace{-2mm}
\end{figure*}

Existing RGB-IR object detectors \cite{zhu2025wavemamba,yuan2024c2former,zhao2026rgbt,zhao2025removal} primarily focus on designing complex fusion modules to enhance robustness against environmental disturbances, while paying limited attention to the uneven preservation of modality-specific robustness during joint optimization. As illustrated in Fig.~\ref{fig:intro_motivation}(a), our linear probing experiments reveal that multimodal joint training leads to more severe robustness degradation in both RGB and IR representations compared with independent unimodal training, particularly as the severity of salt-and-pepper noise increases. This observation suggests that optimizing the overall multimodal detection objective can not preserve the robustness of individual modalities, thereby compromising the reliability of RGB-IR object detectors under complex conditions.

To alleviate modality-specific robustness degradation, Sharpness-Aware Minimization (SAM) \cite{foret2020sharpness} offers a promising optimization strategy by encouraging convergence toward flatter minima, which are often associated with robustness to parameter perturbations and data variability \cite{dinh2017sharp,hochreiter1997flat}. Motivated by this, we consider that similar ideas could be used to solve the above issues. However, directly applying SAM to multimodal detection faces two critical challenges.

\noindent\textbf{Challenge 1: Imbalanced robustness improvement.} As shown in Fig.~\ref{fig:intro_motivation}(b), conventional SAM optimizes the sharpness of the overall multimodal objective without explicitly considering the robustness of individual modalities. Consequently, improvements in overall generalization cannot translate into consistent robustness gains across RGB and IR representations, leaving modality robustness imbalanced.

\noindent\textbf{Challenge 2: Inflexible perturbation adjustment.} As shown in Fig.~\ref{fig:intro_motivation}(b), SAM employs a fixed perturbation allocation without considering the heterogeneous robustness of individual modalities. Thus, it cannot adapt perturbation strengths according to modality-specific vulnerabilities, limiting the effectiveness of robustness optimization.

Motivated by these observations, we propose \textbf{M}odality-\textbf{S}ensitive \textbf{S}harpness-\textbf{A}ware \textbf{M}inimization (\textbf{MS-SAM}) for RGB-IR object detection, which aims to alleviate modality robustness degradation through targeted sharpness-aware optimization. Specifically, we first introduce a \textbf{M}odality-specific \textbf{S}ensitivity \textbf{E}stimation (MSE) strategy that employs symmetric parameter perturbations to characterize the local loss curvature of individual modality branches, thereby identifying their heterogeneous optimization sensitivities. Building upon this estimation, we develop a \textbf{S}ensitivity-guided \textbf{P}erturbation \textbf{A}llocation (SPA) strategy that selectively perturbs the more sensitive modality and dynamically adjusts the perturbation radius according to its sensitivity relative to historical estimates. By integrating modality-sensitive perturbations into joint multimodal optimization, MS-SAM encourages more stable modality representations while preserving cross-modal complementarity, as shown in Fig.~\ref{fig:intro_motivation}(c). Notably, our approach can be seamlessly incorporated into existing RGB-IR detectors without introducing additional network parameters or modifying their fusion architectures. Our contributions in this paper are summarized as follows:

\ding{202} We investigate RGB-IR object detection from the perspective of modality-specific robustness and reveal that multimodal joint training can exacerbate robustness degradation in individual modalities under perturbations.

\ding{203} We propose a novel MS-SAM optimization strategy that integrates Modality-specific Sensitivity Estimation (MSE) and Sensitivity-guided Perturbation Allocation (SPA) to characterize modality-specific loss curvature and adaptively adjust perturbation strengths, thereby promoting more balanced modalities robustness during joint optimization.

\ding{204} Extensive experiments on three representative RGB-IR detection benchmarks demonstrate the effectiveness of MS-SAM across different fusion architectures, achieving superior detection performance compared with other methods.

\section{Related Work}
\subsection{RGB-IR Object Detection}
RGB-IR object detection combines appearance cues from visible images with thermal cues that remain informative under poor illumination. Early studies on RGB-IR object detection examined where to fuse the two modalities. Liu et al.~\cite{liu2016multispectral} compared several fusion stages and demonstrated the effectiveness of combining intermediate convolutional features. Li et al.~\cite{li2019illumination} subsequently introduced illumination-conditioned gating to adjust the relative contributions of the visible and thermal streams. Attention-based methods further expanded the scope of feature interaction. CFT~\cite{qingyun2021cross} applies self-attention to a joint sequence of visible and thermal tokens, while ICAFusion~\cite{shen2024icafusion} iteratively refines the two streams through bidirectional cross-attention with shared parameters. To account for spatial discrepancies between the two modalities, C$^2$Former~\cite{yuan2024c2former} uses cross-attention to jointly calibrate features and aggregate complementary cues. 

Different from these approaches, we investigate RGB-IR object detection from the perspective of modality robustness and propose a novel MS-SAM strategy to achieve balanced robustness improvements during joint optimization.

\subsection{Sharpness-Aware Minimization}
Foret et al.~\cite{foret2020sharpness} introduced Sharpness-Aware Minimization (SAM) to improve generalization by minimizing the worst-case training loss within a bounded neighborhood of the model parameters. Subsequent studies refined the geometry of this neighborhood and the criteria used to assess local flatness. ASAM~\cite{kwon2021asam} defines a parameter-dependent neighborhood to make sharpness invariant to loss-preserving rescaling, while Fisher SAM~\cite{kim2022fisher} constructs ellipsoidal neighborhoods using the Fisher information metric. GSAM~\cite{zhuang2022surrogate} explicitly reduces the gap between perturbed and unperturbed losses, and GAM~\cite{zhang2023gradient} characterizes first-order flatness through the maximum gradient norm within the perturbation neighborhood. Friendly-SAM~\cite{li2024friendly} subtracts a moving-average estimate of the full gradient from the minibatch gradient before computing the perturbation, emphasizing batch-specific gradient variation. To reduce training overhead, ESAM~\cite{du2021efficient} combines stochastic weight perturbation with sharpness-sensitive sample selection, while LookSAM~\cite{liu2022towards} performs the inner ascent step periodically. In our paper, we design a novel SAM-based optimization strategy called MS-SAM, which improves and balances the robustness of each modality during multimodal joint training.

\section{Method}

\begin{figure*}[t]
    \centering
    \includegraphics[width=\textwidth]{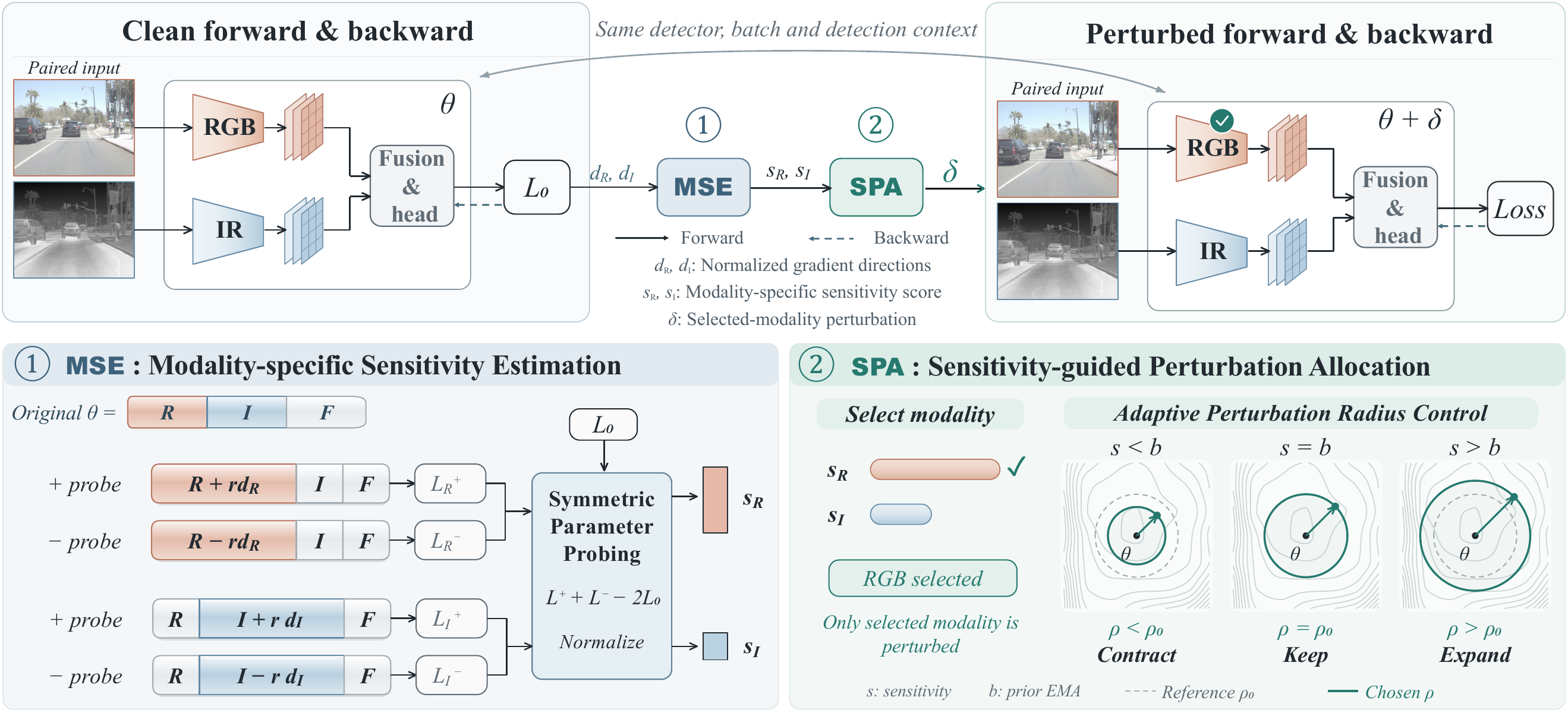}
    \caption{
        \textbf{Overview of our MS-SAM framework.} MSE estimates modality-specific sensitivity scores  using symmetric parameter probes. SPA selects the more sensitive modality and adaptively adjusts its perturbation strength. Only the selected modality is perturbed, while all trainable detector parameters are jointly optimized using the resulting loss. The check mark in the upper-right panel identifies the modality         selected for perturbation (RGB in this example).
    }
    \label{fig:method}
\end{figure*}

\subsection{Preliminaries on SAM Optimization}

Let $\mathcal{D}=\{(x_i,y_i)\}_{i=1}^{N}$ denote the training dataset, and $f_\theta$ represent a model parameterized by $\theta$. The empirical risk is defined as
\begin{equation}
\mathcal{L}_{\mathcal{D}}(\theta)
=\frac{1}{N}\sum_{i=1}^{N}\ell\bigl(f_\theta(x_i),y_i\bigr),
\label{eq:sam_empirical_risk}
\end{equation}
where $\ell$ denotes the task loss. Unlike conventional empirical risk minimization, Sharpness-Aware Minimization (SAM)~\cite{foret2020sharpness} aims to improve model generalization by minimizing the worst-case loss within a parameter neighborhood. Specifically, its optimization objective is formulated as
\begin{equation}
\begin{aligned}
&\min_\theta\;\mathcal{L}_{\mathcal{D}}^{\mathrm{SAM}}(\theta)
+\frac{\lambda}{2}\|\theta\|_2^2,\\
&\mathcal{L}_{\mathcal{D}}^{\mathrm{SAM}}(\theta)
=\max_{\|\epsilon\|_2\leq\rho}
\mathcal{L}_{\mathcal{D}}(\theta+\epsilon),
\end{aligned}
\label{eq:sam_objective}
\end{equation}
where $\epsilon$ denotes the parameter perturbation, $\rho>0$ controls the neighborhood radius, and $\lambda\geq0$ is the weight decay coefficient. The SAM objective can be further decomposed into the empirical risk and local sharpness:
\begin{equation}
\begin{aligned}
\mathcal{L}_{\mathcal{D}}^{\mathrm{SAM}}(\theta)
&=\mathcal{L}_{\mathcal{D}}(\theta)+S_\rho(\theta),\\
S_\rho(\theta)
&=\max_{\|\epsilon\|_2\leq\rho}
\bigl[\mathcal{L}_{\mathcal{D}}(\theta+\epsilon)
-\mathcal{L}_{\mathcal{D}}(\theta)\bigr],
\end{aligned}
\label{eq:sam_sharpness}
\end{equation}
where $S_\rho(\theta)$ measures the maximum loss increase within the parameter neighborhood. By jointly minimizing the empirical risk and local sharpness, SAM encourages convergence toward flatter minima with improved generalization.

\subsection{Modality-Sensitive SAM} 
\noindent\ding{202} \textbf{Modality-specific Sensitivity Estimation.}
In RGB-IR object detection, different modality branches may exhibit heterogeneous optimization sensitivities, leading to imbalanced robustness improvements during joint training. However, conventional SAM perturbs the entire parameter space based on the overall detection loss, without explicitly considering modality-specific sensitivities. To address this limitation, we propose a \emph{Modality-specific Sensitivity Estimation} (MSE) strategy that employs symmetric parameter perturbations to characterize the local loss curvature of individual modality branches, providing guidance for perturbation allocation.

Specifically, let $\mathcal{M}=\{R,I\}$ denote the RGB and infrared modalities, respectively. For each modality $m$, we define a projection operator $P_m$ that retains only its modality-specific parameters, excluding the other modality and shared fusion modules. Given a paired mini-batch $\mathcal{B}_t$, we first obtain the detection context $\mathcal{C}_t$, including target assignments, proposals, and sampling results when applicable. The local detection objective is defined as
\begin{equation}
    \ell_t(\theta)
    =
    \mathcal{L}(\theta;\mathcal{B}_t,\mathcal{C}_t),
    \qquad
    L_0=\ell_t(\theta_t).
    \label{eq:msam_local_objective}
\end{equation}
The detection context remains fixed during probing, while features and predictions are recomputed to ensure consistent loss comparisons. Based on the unperturbed gradient, we construct a normalized direction for each modality:
\begin{equation}
    g_t=\nabla_{\theta}\ell_t(\theta_t),
    \qquad
    d_m=\frac{P_m g_t}{\|P_m g_t\|_2}.
    \label{eq:msam_direction}
\end{equation}
We then apply symmetric perturbations with a shared radius $r>0$ and evaluate the corresponding detection losses:
\begin{equation}
    L_m^{\pm}=\ell_t(\theta_t\pm r d_m).
    \label{eq:msam_probes}
\end{equation}

A straightforward sensitivity measure is the loss increase under a single perturbation. However, this response is influenced by both the gradient magnitude and local curvature. Specifically, a Taylor expansion gives
\begin{equation}
    L_m^+-L_0
    =
    r\|P_m g_t\|_2
    +\frac{r^2}{2}d_m^\top H_t d_m
    +O(r^3),
    \label{eq:msam_one_sided}
\end{equation}
where $H_t=\nabla_{\theta}^{2}\ell_t(\theta_t)$ denotes the Hessian. Thus, a larger one-sided loss increase does not necessarily indicate higher curvature, as it may be dominated by the first-order gradient term. To isolate the curvature contribution, we introduce a symmetric loss difference:
\begin{equation}
    q_m=L_m^++L_m^--2L_0.
    \label{eq:msam_symmetric_difference}
\end{equation}
By canceling the first-order terms, the symmetric difference approximates the modality-specific directional curvature under sufficient smoothness:
\begin{equation}
    \frac{q_m}{r^2}
    =
    d_m^\top H_t d_m+O(r^2).
    \label{eq:msam_curvature}
\end{equation}

Based on this estimation, we define the normalized modality-sensitivity score as
\begin{equation}
    s_m
    =
    \frac{[q_m]^+_{\tau_m}}
         {r^2\max(|L_0|,1)},
    \qquad
    [q]^+_{\tau}
    =
    \begin{cases}
        q, & q>\tau,\\
        0, & \text{otherwise}.
    \end{cases}
    \label{eq:msam_sensitivity}
\end{equation}
where $\tau_m$ is a numerical threshold for suppressing negligible responses, and the normalization factor reduces variations in loss scale. A larger $s_m$ indicates stronger positive directional curvature and greater sensitivity to parameter perturbations. These scores guide the subsequent \emph{Sensitivity-guided Perturbation Allocation} (SPA) to adaptively regularize the more sensitive modality during joint optimization.

\noindent\ding{203} \textbf{Sensitivity-guided Perturbation Allocation.}
Modality-specific sensitivity varies across RGB and IR branches and evolves during training. However, conventional SAM applies globally normalized perturbations with a fixed radius, overlooking these heterogeneous optimization sensitivities. Moreover, perturbing both modalities simultaneously couples their loss responses through cross-modal fusion, making targeted regularization difficult. To address these limitations, we propose a \emph{Sensitivity-guided Perturbation Allocation} (SPA) strategy that selectively perturbs the more sensitive modality and adaptively adjusts the perturbation radius according to its historical sensitivity. The overall procedure is summarized in Algorithm~\ref{alg:curvature_selective_sam}.

Based on the scores $s_m$ estimated by MSE, we select the modality exhibiting stronger local curvature:
\begin{equation}
    m_t=\mathop{\arg\max}_{m\in\mathcal{M}}s_m,
    \qquad
    s_t=s_{m_t},
    \label{eq:msam_selection}
\end{equation}
where $m_t$ denotes the selected modality, and $s_t$ is its sensitivity score. By concentrating perturbations on the more sensitive modality, SPA applies targeted sharpness-aware regularization while avoiding simultaneous perturbations of heterogeneous feature streams. The selection is dynamically updated at each optimization step, allowing the perturbation target to adapt to changing modality sensitivities.

However, a fixed perturbation radius cannot accommodate changes in modality sensitivity throughout training. Therefore, we maintain an exponential moving average (EMA) \cite{morales2024exponential} of historical sensitivity scores to adaptively control the perturbation strength. Given the historical reference $b_{t-1}$, the perturbation radius $\boldsymbol{\rho}$ is defined as
\begin{equation}
    \rho_t
    =
    \rho_0
    \left(
        1+\alpha
        \frac{s_t-b_{t-1}}
             {s_t+b_{t-1}+\varepsilon}
    \right),
    \label{eq:msam_adaptive_radius}
\end{equation}
where $\rho_0>0$ is the reference radius, $0\leq\alpha<1$ controls the adjustment strength, and $\varepsilon>0$ ensures numerical stability. The historical reference is subsequently updated as
\begin{equation}
    b_t=\beta b_{t-1}+(1-\beta)s_t,
    \label{eq:msam_ema}
\end{equation}
where $0\leq\beta<1$ is the EMA decay factor. Notably, the current radius is computed before updating the historical reference, preventing the current sensitivity estimate from affecting its own reference.

When $s_t>b_{t-1}$, the selected modality exhibits stronger local curvature than its historical reference, leading to a larger perturbation radius and stronger sharpness-aware regularization. Conversely, a lower sensitivity score reduces the radius to avoid excessive perturbations. In this way, SPA dynamically adjusts the regularization strength according to the evolving optimization sensitivity of each modality.

\begin{algorithm}[tbp]
\caption{\textbf{: Overview of our MS-SAM.}}

\label{alg:curvature_selective_sam}

\small
\algrenewcommand\algorithmicindent{1em}
\algrenewcommand{\algorithmicrequire}{\textbf{Input:}}
\algrenewcommand{\algorithmicensure}{\textbf{Output:}}
\begin{algorithmic}[1]
\Require Paired data $\mathcal{D}$;
modalities $\mathcal{M}=\{R,I\}$ (RGB and infrared);
initial parameters $\theta_0$;
optimizer $\mathcal{U}$;
radii $r,\rho_0$;
coefficients $\alpha,\beta$.
\Ensure Trained detector $f_\theta$.

\State $b\gets0$ \Comment{Initialize EMA}
\For{\textit{each SAM update $t$}}
  \State Sample a paired mini-batch $\mathcal{B}_t\sim\mathcal{D}$.
  \State Compute $L_0$ with fixed context $\mathcal{C}_t$
    using Eq.~\eqref{eq:msam_local_objective}.
  \State Compute the clean gradient $g_t$
    using Eq.~\eqref{eq:msam_direction}.

  \For{\textit{each modality $m\in\mathcal{M}$}}
    \State Compute the normalized direction $d_m$
      using Eq.~\eqref{eq:msam_direction}.
    \State Evaluate symmetric probe losses $L_m^{\pm}$
      using Eq.~\eqref{eq:msam_probes}.
    \State Estimate sensitivity $s_m$ using
      Eqs.~\eqref{eq:msam_symmetric_difference}
      and~\eqref{eq:msam_sensitivity}.
  \EndFor

  \State Select modality $m_t$ and its score $s_t$
    using Eq.~\eqref{eq:msam_selection}.
  \State Set $\rho_t$ by Eq.~\eqref{eq:msam_adaptive_radius},
    then update $b_t$ by Eq.~\eqref{eq:msam_ema}.
  \State Perturb only the selected modality with $\delta_t$
    from Eq.~\eqref{eq:msam_formal_perturbation}.
  \State Compute the full-model gradient $\widetilde g_t$
    using Eq.~\eqref{eq:msam_formal_gradient}.
  \State Restore $\theta_t$ and update the full model
    using Eq.~\eqref{eq:msam_update}.
\EndFor

\State \Return $f_\theta$.
\end{algorithmic}
\end{algorithm}

\noindent\ding{204} \textbf{Selective perturbation with joint optimization.}
Although SPA selectively perturbs one modality, the entire RGB-IR detector remains jointly optimized. Given the selected modality $m_t$ and adaptive radius $\rho_t$, we construct the formal perturbation as
\begin{equation}
    \delta_t
    =
    \operatorname{stopgrad}
    \left(
        \rho_t
        \frac{P_{m_t}g_t}{\|P_{m_t}g_t\|_2}
    \right).
    \label{eq:msam_formal_perturbation}
\end{equation}
Here, $P_{m_t}$ restricts the perturbation to the selected modality-specific parameters, leaving the other modality and shared modules unperturbed. The $\operatorname{stopgrad}$ operator prevents gradients from propagating through perturbation construction.

Unlike independent modality optimization, the perturbed loss is evaluated using the complete RGB-IR detection network. We compute the corresponding gradient with respect to all trainable parameters:
\begin{equation}
    \widetilde g_t
    =
    \left.
    \nabla_{\vartheta}\ell_t(\vartheta)
    \right|_{\vartheta=\theta_t+\delta_t}.
    \label{eq:msam_formal_gradient}
\end{equation}
After restoring the original parameters, the detector is updated using the base optimizer:
\begin{equation}
    \theta_{t+1}
    =
    \mathcal U(\theta_t,\widetilde g_t),
    \label{eq:msam_update}
\end{equation}
where $\mathcal U$ denotes the optimizer with its learning rate, weight decay, and internal states. As summarized in Algorithm~\ref{alg:curvature_selective_sam}, only the selected modality is perturbed, while both modality backbones, fusion modules, and detection heads are jointly updated. This design combines targeted modality-specific regularization with complementary multimodal learning.

\begin{table}[t]
  \centering

  \def\samval#1#2{%
    #1\rlap{\textsubscript{%
      \normalfont\fontsize{5.5}{6}\selectfont
      \textcolor{red}{\ensuremath{#2}}}}}

  \caption{Comparison of detection performance measured by mAP on the FLIR and LLVIP datasets. Red subscripts \textcolor{red}{$\blacktriangle$} indicate improvements over the corresponding baseline.}
 
  \label{tab:flir_llvip_comparison}

  \fontsize{9}{11}\selectfont
  \renewcommand{\arraystretch}{1.0}
  \setlength{\tabcolsep}{1.5pt}

  \def\samcolwidth{3.9em}
  \sbox0{\textbf{Modality}}
  \edef\sammodwidth{\the\wd0}
  \edef\sammethodwidth{%
    \the\dimexpr(\columnwidth-\sammodwidth
      -\samcolwidth-\samcolwidth
      -6\tabcolsep-2\arrayrulewidth-0.7em)\relax}

  \begin{tabular}{%
    @{}>{\raggedright\arraybackslash}p{\sammethodwidth}
    |>{\centering\arraybackslash}p{\sammodwidth}|
    *{2}{>{\hspace*{-0.7em}}w{c}{\samcolwidth}}
    @{\hspace{0.7em}}%
  }
    \toprule
    \textbf{Method}
      & \textbf{Modality}
      & \textbf{FLIR}
      & \textbf{LLVIP} \\
    \midrule

    RetinaNet~\cite{lin2017focal}
      & \multirow{4}{*}{RGB} & 21.9 & 42.8 \\
    Faster R-CNN~\cite{ren2015faster}
      & & 28.9 & 45.1 \\
    DDQ-DETR~\cite{zhang2023dense}
      & & 30.9 & 46.7 \\
    YOLOv8m~\cite{jocher2023ultralytics}
      & & 27.8 & 51.7 \\
    \midrule

    RetinaNet~\cite{lin2017focal}
      & \multirow{4}{*}{IR} & 31.5 & 55.1 \\
    Faster R-CNN~\cite{ren2015faster}
      & & 37.6 & 54.5 \\
    DDQ-DETR~\cite{zhang2023dense}
      & & 37.1 & 58.6 \\
    YOLOv8m~\cite{jocher2023ultralytics}
      & & 36.5 & 58.9 \\
    \midrule

    Halfway Fusion~\cite{liu2016multispectral}
      & \multirow{13}{*}{RGB+IR} & 35.9 & 55.3 \\
    MMI-Det~\cite{zeng2024mmi}
      & & 40.5 & 64.4 \\
    CrossFormer~\cite{lee2024crossformer}
      & & 42.1 & 65.1 \\
    CFT~\cite{qingyun2021cross}
      & & 40.2 & 63.6 \\
    CSAA~\cite{cao2023multimodal}
      & & 41.3 & 59.2 \\
    RSDet~\cite{zhao2025removal}
      & & 43.3 & 61.3 \\
    ICAFusion~\cite{shen2024icafusion}
      & & 41.4 & 64.5 \\
    UniRGB-IR~\cite{yuan2025unirgb}
      & & 44.1 & 63.2 \\
    EI$^{2}$Det~\cite{hu2025ei}
      & & -- & 63.9 \\
    M-SpecGene~\cite{zhou2025m}
      & & 44.7 & 65.3 \\
    Fusion-Mamba~\cite{dong2025fusion}
      & & 47.0 & 64.3 \\
    DeformCAT~\cite{hu2025deformable}
      & & 46.9 & 65.4 \\
    M$^{2}$D-LIF~\cite{zhao2025rethinking}
      & & 46.1 & 66.5 \\
    \midrule

    \rowcolor{gray!20}[0pt][0.7em]
    Half. Fus. + MS-SAM
      &
      & \samval{37.3}{\blacktriangle\,1.4}
      & \samval{57.3}{\blacktriangle\,2.0} \\

    \rowcolor{gray!20}[0pt][0.7em]
    RSDet + MS-SAM
      &
      & \samval{45.0}{\blacktriangle\,1.7}
      & \samval{62.2}{\blacktriangle\,0.9} \\

    \rowcolor{gray!20}[0pt][0.7em]
    \textbf{DeformCAT + MS-SAM}
      & \multirow{-3}{*}{RGB+IR}
      & \samval{\textbf{48.1}}{\blacktriangle\,1.2}
      & \samval{\textbf{67.2}}{\blacktriangle\,1.8} \\

    \bottomrule
  \end{tabular}
   \vspace{-0.3cm}
\end{table}

\begin{table*}[t]
  \centering

  \def\samval#1#2{%
    #1\rlap{\textsubscript{%
      \normalfont\fontsize{5.5}{6}\selectfont
      \textcolor{red}{\ensuremath{#2}}}}}

  \caption{Detection performance measured by MR$^{-2}$ (\%) on the KAIST dataset under the \textit{All} setting of different distances, occlusion levels, and light conditions (Day and Night). The distances consist of `Near' (115 $\leq$ \emph{height}), `Medium' (45 $\leq$ \emph{height} $<$ 115) and `Far' (1 $\leq$ \emph{height} $<$ 45), while occlusion levels consist of `None' (never occluded), `Partial' (occluded to some extent up to half) and `Heavy' (mostly occluded). Red subscripts indicate performance improvements (\textcolor{red}{$\blacktriangle$}, lower MR) or degradations (\textcolor{red}{$\blacktriangledown$}, higher MR) relative to the baseline.}
  \label{tab:kaist_compare}

  \fontsize{10}{11}\selectfont
  \setlength{\tabcolsep}{1.5pt}
  \renewcommand{\arraystretch}{1.1}

  \sbox0{\textbf{DeformCAT + MS-SAM}}
  \edef\sammethodwidth{\the\wd0}
  \edef\samcolwidth{%
    \the\dimexpr(\textwidth-\sammethodwidth-18\tabcolsep-0.7em)/9\relax}

  \begin{tabular}{@{}w{l}{\sammethodwidth}*{9}{>{\hspace*{-0.8em}}w{c}{\samcolwidth}}@{\hspace{0.7em}}}
    \toprule
    \multirow{2}{*}{\textbf{Method}}
      & \multicolumn{3}{c}{\hspace*{-0.8em}\textbf{Scale}}
      & \multicolumn{3}{c}{\hspace*{-0.8em}\textbf{Occlusion}}
      & \multicolumn{3}{c@{\hspace{0.7em}}}{\hspace*{-0.8em}\textbf{All setting}} \\
    \cmidrule(lr){2-4}
    \cmidrule(lr){5-7}
    \cmidrule(l){8-10}
      & \textbf{Near} & \textbf{Medium} & \textbf{Far}
      & \textbf{None} & \textbf{Partial} & \textbf{Heavy}
      & \textbf{Day} & \textbf{Night} & \textbf{All} \\
    \midrule

    IAF R-CNN~\cite{li2019illumination}
      & 1.0 & 25.5 & 77.8 & 40.2 & 48.4 & 69.8 & 42.5 & 47.7 & 44.2 \\
    IATDNN+IASS~\cite{guan2019fusion}
      & 0.0 & 28.6 & 83.4 & 45.4 & 46.3 & 64.6 & 49.0 & 49.4 & 49.0 \\
    Halfway Fusion~\cite{liu2016multispectral}
      & 0.1 & 14.2 & 43.5 & 22.6 & 33.8 & 61.1 & 28.3 & 26.5 & 28.1 \\
    CIAN~\cite{zhang2019cross}
      & 3.7 & 19.0 & 55.8 & 30.3 & 41.6 & 62.5 & 36.0 & 32.4 & 35.5 \\
    AR-CNN~\cite{zhang2019weakly}
      & 0.0 & 16.1 & 69.0 & 31.4 & 68.6 & 55.7 & 34.4 & 36.1 & 35.0 \\
    MBNet~\cite{zhou2020improving}
      & 0.0 & 16.1 & 56.0 & 27.7 & 35.4 & 59.1 & 32.4 & 31.0 & 31.9 \\
    TSFADet~\cite{yuan2022translation}
      & 0.0 & 16.0 & 50.7 & 25.6 & 27.3 & 65.7 & 31.8 & 27.4 & 30.7 \\
    CAGTDet~\cite{yuan2024improving}
      & 0.0 & 14.0 & 49.4 & 24.5 & 33.2 & 59.4 & 28.8 & 27.7 & 29.0 \\
    RSDet~\cite{zhao2025removal}
      & 0.0 & 12.5 & 44.1 & 21.7 & 39.5 & 60.4 & 26.8 & 30.9 & 27.9 \\
    C$^2$Former~\cite{yuan2024c2former}
      & 0.0 & 13.7 & 48.1 & 23.9 & 32.8 & 57.8 & 25.8 & 26.5 & 26.0 \\
    UniRGB-IR~\cite{yuan2025unirgb}
      & 0.0 & 13.4 & 38.2 & 20.3 & 31.7 & 55.0 & 25.9 & 24.0 & 25.2 \\
    M-SpecGene~\cite{zhou2025m}
      & 0.0 & 12.1 & 34.6 & 18.2 & 33.3 & 55.9 & 25.7 & 19.4 & 23.7 \\
    DeformCAT~\cite{hu2025deformable}
      & 0.0 & 12.1 & 29.4 & 16.9 & 23.4 & 47.6 & 23.8 & 15.9 & 21.2 \\
    M$^{2}$D-LIF~\cite{zhao2025rethinking}
      & 0.0 & 11.0 & 31.6 & 17.0 & 18.8 & 44.2 & 22.3 & 16.3 & 20.4 \\
    \midrule

    \rowcolor{gray!20}[0pt][0.7em] Half. Fus. + MS-SAM
      & \samval{0.0}{\blacktriangle\,0.1}
      & \samval{12.3}{\blacktriangle\,1.9}
      & \samval{38.0}{\blacktriangle\,5.5}
      & \samval{19.5}{\blacktriangle\,3.1}
      & \samval{34.6}{\blacktriangledown\,0.8}
      & \samval{61.3}{\blacktriangledown\,0.3}
      & \samval{27.0}{\blacktriangle\,1.2}
      & \samval{22.7}{\blacktriangle\,3.9}
      & \samval{25.8}{\blacktriangle\,2.3} \\

    \rowcolor{gray!20}[0pt][0.7em] RSDet + MS-SAM
      & \samval{0.1}{0.0}
      & \samval{10.4}{\blacktriangle\,2.0}
      & \samval{37.0}{\blacktriangle\,7.1}
      & \samval{18.2}{\blacktriangle\,3.5}
      & \samval{33.7}{\blacktriangle\,5.8}
      & \samval{56.0}{\blacktriangle\,4.4}
      & \samval{23.1}{\blacktriangle\,3.7}
      & \samval{27.0}{\blacktriangle\,3.9}
      & \samval{24.3}{\blacktriangle\,3.6} \\

    \rowcolor{gray!20}[0pt][0.7em] \textbf{DeformCAT + MS-SAM}
      & \samval{\textbf{0.0}}{0.0}
      & \samval{\textbf{11.4}}{\blacktriangle\,0.6}
      & \samval{\textbf{23.9}}{\blacktriangle\,5.5}
      & \samval{\textbf{14.9}}{\blacktriangle\,2.0}
      & \samval{\textbf{20.6}}{\blacktriangle\,2.8}
      & \samval{\textbf{44.3}}{\blacktriangle\,3.3}
      & \samval{\textbf{21.4}}{\blacktriangle\,2.4}
      & \samval{\textbf{14.3}}{\blacktriangle\,1.6}
      & \samval{\textbf{19.0}}{\blacktriangle\,2.2} \\

    \bottomrule
  \end{tabular}
\end{table*}

\section{Experiments}

\subsection{Datasets and Evaluation Metrics}

\noindent\textbf{FLIR-aligned:} This dataset \cite{zhang2020multispectral} contains 5,142 aligned RGB--infrared image pairs captured in daytime and nighttime scenes, with 4,129 for training and 1,013 for testing. 
\noindent\textbf{LLVIP:} This dataset focuses on pedestrian detection and contains 15,488 aligned visible--infrared image pairs, including 12,025 training pairs and 3,463 testing pairs. 

\noindent\textbf{KAIST:}  It is another large-scale dataset with RGB-IR image pairs \cite{hwang2015multispectral}. The dataset consists of 95,328 image pairs with a total of 103,128 pedestrian annotations and 1,182 unique pedestrians. Since the problematic annotations in original dataset, our model is trained on new annotations \cite{zhang2019weakly} and inferred using the improved annotations \cite{liu2016multispectral}. The entire test set (All) contains 2252 frames sampled every 20th frame from videos, among which 1455 images are captured during daytime and the rest 797 images are during nighttime.
\noindent\textbf{Evaluation metrics:} For FLIR-aligned and LLVIP datasets, we use mean average precision (\textbf{mAP}) averaged over IoU thresholds from 0.50 to 0.95 in increments of 0.05.
As for KAIST dataset, we adopt the log-average miss rate (\textbf{MR$^{-2}$}) averaged over the false positives per image (FPPI) range of $10^{-2}$ to $10^{0}$. Higher mAP and lower MR$^{-2}$ indicate better object detection performance.

\subsection{Implementation Details}

All experiments are conducted on NVIDIA A100 80GB GPUs.
We evaluate the proposed training strategy on three detector architectures:
Halfway Fusion~~\cite{liu2016multispectral}, RSDet~\cite{zhao2025removal}, and DeformCAT~\cite{hu2025deformable}. Unless otherwise specified, we retain the detection framework and training configuration provided in each architecture's publicly available implementation.


\subsection{Overall Performance}

We evaluate our MS-SAM strategy on FLIR, LLVIP, and KAIST using three representative detector architectures: Halfway Fusion~~\cite{liu2016multispectral}, RSDet~\cite{zhao2025removal}, and DeformCAT~\cite{hu2025deformable}. These baselines cover simple feature fusion, weighted-based fusion, and attention-based fusion, respectively. Our strategy preserves the original detector architecture without introducing complex fusion modules or additional model parameters.

\begin{table*}[t]
\centering
\caption{Robustness performance to salt-and-pepper noise applied to RGB, IR, or both modalities on FLIR dataset. Clean entries give mAP (\%) only; corrupted entries additionally give the relative decrease from their own clean result as red subscripts. Red subscripts \textcolor{red}{$\blacktriangledown$} indicate the relative mAP decrease from each model's own clean performance. 
Bold indicates the smaller relative decrease within each baseline/ours pair.}
\label{tab:flir_salt_pepper_robustness}
\def\FLIRcell#1#2{%
  #1\textsubscript{\fontsize{5.5}{6}\selectfont
    \textcolor{red}{\ensuremath{\blacktriangledown\,}#2\%}}}

\setlength{\tabcolsep}{2.5pt}
\renewcommand{\arraystretch}{1.0}
\small
\resizebox{\textwidth}{!}{%
\begin{tabular}{l*{10}{c}}
\toprule
\multirow{2}{*}{Method} & \multirow{2}{*}{Clean} & \multicolumn{3}{c}{RGB only} & \multicolumn{3}{c}{IR only} & \multicolumn{3}{c}{RGB + IR} \\
\cmidrule(lr){3-5}\cmidrule(lr){6-8}\cmidrule(lr){9-11}
 & & $p=0.001$ & $p=0.003$ & $p=0.01$ & $p=0.001$ & $p=0.003$ & $p=0.01$ & $p=0.001$ & $p=0.003$ & $p=0.01$ \\
\midrule
Halfway Fusion~\cite{liu2016multispectral} & 35.9 & \textbf{\FLIRcell{35.6}{0.9}} & \FLIRcell{35.0}{2.5} & \FLIRcell{33.1}{7.7} & \FLIRcell{34.8}{3.0} & \textbf{\FLIRcell{33.1}{7.8}} & \textbf{\FLIRcell{28.3}{21.1}} & \FLIRcell{34.6}{3.5} & \textbf{\FLIRcell{31.6}{11.9}} & \textbf{\FLIRcell{23.3}{34.9}} \\
\rowcolor{gray!20}\textbf{Half. Fus. + MS-SAM}& \textbf{37.3} & \FLIRcell{36.9}{1.1} & \textbf{\FLIRcell{36.4}{2.4}} & \textbf{\FLIRcell{34.9}{6.6}} & \textbf{\FLIRcell{36.3}{2.7}} & \FLIRcell{34.2}{8.4} & \FLIRcell{28.7}{23.1} & \textbf{\FLIRcell{36.0}{3.5}} & \FLIRcell{32.6}{12.6} & \FLIRcell{23.8}{36.3} \\
\midrule
RSDet~\cite{zhao2025removal}& 43.3 & \FLIRcell{42.3}{2.3} & \FLIRcell{40.8}{5.8} & \FLIRcell{36.9}{14.7} & \FLIRcell{41.5}{4.2} & \FLIRcell{38.4}{11.4} & \FLIRcell{28.0}{35.4} & \FLIRcell{40.6}{6.2} & \FLIRcell{35.5}{18.0} & \FLIRcell{18.3}{57.7} \\
\rowcolor{gray!20}\textbf{RSDet + MS-SAM} & \textbf{45.0} & \textbf{\FLIRcell{44.4}{1.3}} & \textbf{\FLIRcell{43.0}{4.3}} & \textbf{\FLIRcell{39.7}{11.8}} & \textbf{\FLIRcell{43.6}{3.0}} & \textbf{\FLIRcell{41.0}{8.8}} & \textbf{\FLIRcell{32.3}{28.3}} & \textbf{\FLIRcell{42.9}{4.5}} & \textbf{\FLIRcell{38.4}{14.6}} & \textbf{\FLIRcell{20.5}{54.3}} \\
\midrule
DeformCAT~\cite{hu2025deformable} & 46.9 & \FLIRcell{46.3}{1.2} & \FLIRcell{46.0}{1.8} & \FLIRcell{44.9}{4.3} & \FLIRcell{46.2}{1.4} & \FLIRcell{45.2}{3.6} & \FLIRcell{41.6}{11.2} & \FLIRcell{45.7}{2.5} & \FLIRcell{44.0}{6.2} & \FLIRcell{35.8}{23.7} \\
\rowcolor{gray!20}\textbf{DeformCAT + MS-SAM}& \textbf{48.1} & \textbf{\FLIRcell{47.9}{0.5}} & \textbf{\FLIRcell{47.5}{1.2}} & \textbf{\FLIRcell{46.9}{2.6}} & \textbf{\FLIRcell{47.6}{1.1}} & \textbf{\FLIRcell{46.5}{3.3}} & \textbf{\FLIRcell{43.1}{10.5}} & \textbf{\FLIRcell{47.1}{2.1}} & \textbf{\FLIRcell{45.6}{5.3}} & \textbf{\FLIRcell{38.9}{19.2}} \\
\bottomrule
\end{tabular}%
}
\end{table*}

\noindent\textbf{On FLIR and LLVIP datasets.}
We compare our method with other superior RGB–IR object detection methods on the FLIR and LLVIP datasets. Table \ref{tab:flir_llvip_comparison} presents the comparative results, together with the three baseline detectors and their counterparts trained with our method. On FLIR, Halfway Fusion, RSDet, and DeformCAT trained with our method achieve 37.3\%, 45.0\%, and 48.1\% mAP, outperforming their respective baselines by 1.4\%, 1.7\%, and 1.2\%. On LLVIP, the corresponding mAP scores reach 57.3\%, 62.2\%, and 67.2\%, with improvements of 2.0\%, 0.9\%, and 1.8\%, respectively. Notably, DeformCAT trained with our method achieves the highest mAP on both datasets among the methods listed in the table, surpassing Fusion-Mamba on FLIR by 1.1\% and M$^{2}$D-LIF on LLVIP by 0.7\%. These results demonstrate the effectiveness of our method.

\noindent\textbf{On KAIST dataset.}
We further evaluate our method on KAIST under the \textit{All} setting \cite{hwang2015multispectral}, as presented in Table~\ref{tab:kaist_compare}. Halfway Fusion, RSDet, and DeformCAT trained with MS-SAM achieve overall MR$^{-2}$ scores of 25.8\%, 24.3\%, and 19.0\%, reducing the miss rates of their respective baselines by 2.3\%, 3.6\%, and 2.2\%. Besides, DeformCAT trained with MS-SAM achieves the lowest overall miss rate, outperforming all previously RGB--IR detection methods. Furthermore, compared with its baseline, DeformCAT reduces the miss rate by 5.5\% for far pedestrians and 3.3\% under heavy occlusion. These results demonstrate the applicability of the training strategy across different fusion designs, without introducing additional fusion modules or model parameters.

\subsection{Performance Under Noise Disturbance}

To evaluate the robustness performance under noise disturbance, we apply salt-and-pepper noise to the RGB modality, the infrared modality, or both modalities, with noise probabilities of $p=0.001$, $0.003$, and $0.01$. Table~\ref{tab:flir_salt_pepper_robustness} reports the mAP under each condition, with the relative decrease from each model's clean performance shown in red subscripts. Halfway Fusion~~\cite{liu2016multispectral}, RSDet~\cite{zhao2025removal}, and DeformCAT~\cite{hu2025deformable} trained with MS-SAM achieve higher mAP than their respective baselines under all evaluated noise conditions. In particular, RSDet and DeformCAT also exhibit smaller relative performance decreases across all three corruption settings and noise levels. When both modalities are corrupted at \(p=0.01\), DeformCAT trained with our method maintains 38.9\% mAP, compared with 35.8\% for its baseline, and reduces the relative decrease from 23.7\% to 19.2\%. These results demonstrate that our MS-SAM enhances the robustness of the RGB-IR object detection model and improves performance under modality corruption.

\begin{figure*}[t]
  \centering
  \includegraphics[width=0.95\textwidth]{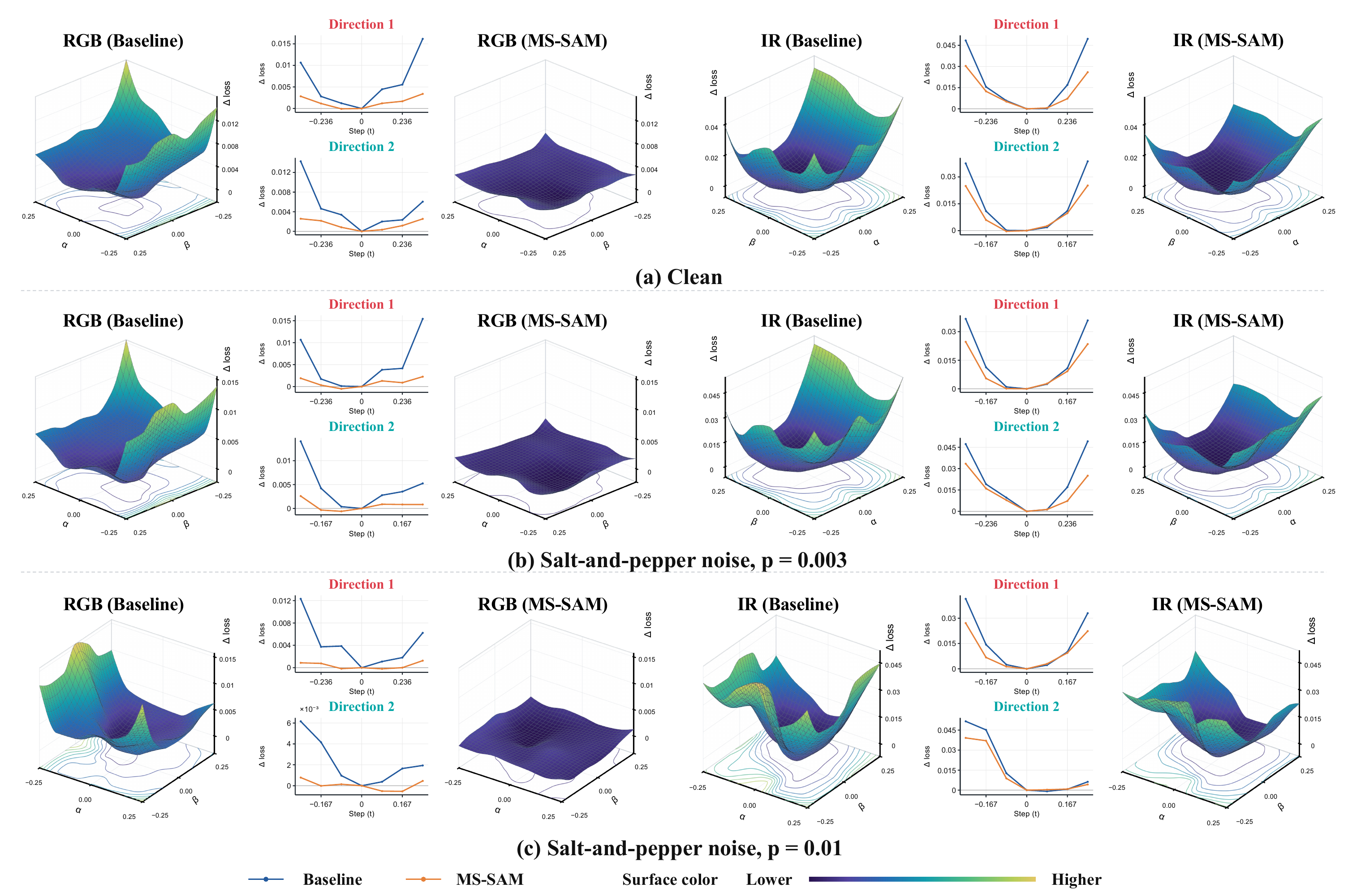}
  \caption{Local loss landscapes and directional profiles of DeformCAT
on FLIR under
(a) clean inputs and salt-and-pepper noise with
(b) $p=0.003$ and (c) $p=0.01$.
Our MS-SAM exhibits smaller local loss
variations than the baseline in the RGB and IR
parameter planes.}
  \label{fig:loss_landscape}
\end{figure*}

To further analyze the effectiveness of MS-SAM, we visualize the local loss landscapes of DeformCAT under clean and noisy conditions following Li et al.~\cite{li2018visualizing}. Specifically, we perturb the RGB and IR backbone parameters separately along two filter-normalized directions while keeping the remaining parameters fixed. As shown in Fig.~\ref{fig:loss_landscape}, MS-SAM produces flatter loss landscapes with smaller loss variations than the baseline under both clean and corrupted inputs. These results indicate that MS-SAM effectively reduces modality-specific sensitivity to parameter perturbations, providing further evidence for its improved detection robustness.

\subsection{Ablation Study}
To evaluate the effectiveness of the proposed MS-SAM, we conduct ablation on FLIR and LLVIP datasets using RSDet~\cite{zhao2025removal} and DeformCAT~\cite{hu2025deformable}. Since MSE and SPA strategies are tightly coupled, removing either component would require redefining the optimization strategy. Thus, we perform an ablation of the internal mechanisms of each strategy.

\noindent\textbf{Effectiveness of perturbation modality selection.}
As shown in Table~\ref{tab:perturbation_ablation}, we compare adaptive modality selection with three fixed perturbation strategies, including RGB-only, IR-only, and both modalities, while maintaining adaptive radius control. Our sensitivity-guided selection consistently achieves the best performance across all settings. Compared with the best fixed strategy, it improves the mAP of RSDet by 0.4\% and 0.6\% on FLIR and LLVIP, respectively, and DeformCAT by 0.4\% and 0.5\%. These results demonstrate the effectiveness of dynamically selecting the more sensitive modality for targeted robustness optimization.

\begin{table}[!t]
  \centering
 \caption{Ablation of perturbation modality selection with adaptive
radius control. 
Results are measured by mAP (\%). The best results are highlighted in \textbf{bold}.}
  \label{tab:perturbation_ablation}
  \small
  \setlength{\tabcolsep}{0pt}
  \renewcommand{\arraystretch}{0.9}
  \begin{tabular*}{\columnwidth}{
@{\extracolsep{\fill}}
>{\centering\arraybackslash}p{0.10\columnwidth}
>{\centering\arraybackslash}p{0.10\columnwidth}
cccc@{}
}
    \toprule
    \multicolumn{2}{c}{\textbf{Modality Selection}}
      & \multicolumn{2}{c}{\textbf{RSDet}}
      & \multicolumn{2}{c}{\textbf{DeformCAT}} \\
    \cmidrule(lr){1-2}\cmidrule(lr){3-4}\cmidrule(l){5-6}
    RGB & IR & FLIR & LLVIP & FLIR & LLVIP \\
    \midrule
         &      & 43.3 & 61.3 & 46.9 & 65.4 \\
    $\checkmark$ &      & 43.8 & 61.5 & 47.6 & 65.6 \\
         & $\checkmark$ & 44.3 & 60.8 & 47.4 & 66.4 \\
    $\checkmark$ & $\checkmark$ & 44.6 & 61.6 & 47.7 & 66.7 \\
    \midrule
    \multicolumn{2}{c}{\textbf{Adaptive (ours)}}
      & \textbf{45.0} & \textbf{62.2}
      & \textbf{48.1} & \textbf{67.2} \\
    \bottomrule
  \end{tabular*}
\end{table}

\begin{table}[!t]
  \centering
\caption{Ablation of perturbation radius with adaptive modality
selection. Results are measured by mAP (\%).
The best results are highlighted in \textbf{bold}.
}
  \label{tab:radius_ablation}
  \small
  \setlength{\tabcolsep}{0pt}
  \renewcommand{\arraystretch}{0.9}
  \begin{tabular*}{\columnwidth}{@{\extracolsep{\fill}}ccccc@{}}
    \toprule
    \multirow{2}{*}{\textbf{Perturbation Radius} $\boldsymbol{\rho}$}
      & \multicolumn{2}{c}{\textbf{RSDet}}
      & \multicolumn{2}{c}{\textbf{DeformCAT}} \\
    \cmidrule(lr){2-3}\cmidrule(l){4-5}
      & FLIR & LLVIP & FLIR & LLVIP \\
    \midrule
    $0.02$ & 43.6 & 61.7 & 47.7 & 66.2 \\
    $0.04$ & 43.8 & 61.0 & 47.6 & 66.7 \\
    $0.06$ & 44.4 & 61.6 & 47.4 & 66.7 \\
    \midrule
    \textbf{Adaptive (ours)}
      & \textbf{45.0} & \textbf{62.2}
      & \textbf{48.1} & \textbf{67.2} \\
    \bottomrule
  \end{tabular*}
\end{table}

\noindent\textbf{Effectiveness of adaptive perturbation radius.}
Table~\ref{tab:radius_ablation} compares our adaptive radius control with three fixed radii ($0.02$, $0.04$, and $0.06$), while maintaining adaptive branch selection. The optimal fixed radius varies across different detectors and datasets, whereas our adaptive strategy consistently achieves superior performance, improving mAP by 0.4--0.6 percentage points over the best fixed settings. These results demonstrate the advantage of adjusting perturbation strength according to evolving modality sensitivity.

\section{Conclusion}
In this paper, we rethink RGB-IR object detection from the perspective of modality robustness and reveal that multimodal joint training exacerbates the robustness degradation of individual modalities. To address this issue, we proposed MS-SAM, a novel sharpness-aware optimization strategy that promotes balanced robustness improvements across RGB and IR modalities. Specifically, MS-SAM integrates MSE to characterize heterogeneous optimization sensitivities and SPA to adaptively adjust perturbations during joint training. Extensive experiments on three RGB-IR detection benchmarks demonstrated that MS-SAM consistently improves detection performance and robustness across different fusion architectures, without introducing additional network parameters. We believe that our method can be further extended to other multimodal perception tasks.

\section*{LLM Usage Statement}
We used ChatGPT to assist with refining manuscript text, code and implementation. No AI tools were used to generate data, or research ideas. The authors take full responsibility for all submitted content.
{
    \small
    \bibliographystyle{ieeenat_fullname}
    \bibliography{main}
}


\end{document}